# Clustering-Based Real-Time Traffic Accident Prediction with Explainable AI for Improved Risk Assessment

Mohamed Mouaici*, and Frédéric Royet
mouaici.med@gmail.com, (mohamed.mouaici,frederic.royet)@logipro.com

***Abstract*—This paper presents a novel approach for real-time traffic accident prediction that leverages a clustering-based methodology and integrates multiple data sources, including historical accident records, traffic conditions, weather information, and road infrastructure characteristics. The proposed system identifies accident-prone zones by analyzing geospatial patterns in accident occurrences and clusters these zones based on multi-criteria similarities. Subsequently, six predictive models are trained separately on each cluster to capture context-specific risk factors. The performance of the cluster-based models is evaluated against a global model trained on the entire dataset, showing that specialized models outperform the global model in detecting accident occurrences, with significant improvements in recall and F1-score. Further, the generalization ability of the approach is assessed by predicting accident occurrences in previously unseen zones, demonstrating the effectiveness of the clustering approach. To enhance interpretability, the integration of LIME (Local Interpretable Model-agnostic Explanations) is proposed to provide textual explanations for each prediction, supporting informed decision-making and proactive accident prevention.**

## I. Introduction

Traffic accidents are a leading cause of mortality and morbidity globally, with approximately 1.19 million deaths annually, as reported by the World Health Organization (WHO), along with millions of injuries [1]. The economic costs, including medical expenses and lost productivity, are significant. As urbanization and motorization rise, the need for proactive measures to enhance road safety has never been more critical. Thus, real-time accident prediction systems have become crucial tools in reducing traffic accidents.

Recent advancements in transportation data collection and machine learning have enhanced crash prediction research. Various methods, including statistical models, machine learning techniques, and data-driven approaches, have been explored to identify accident-prone conditions and assess traffic control strategies [2]–[6]. However, challenges such as limited data standardization, insufficient attention to spatio-temporal dependencies, and a lack of focus on model generalizability and interpretability persist [7], [8]. The need for explainable predictions underscores the importance of developing more adaptable and comprehensive systems.

Reflecting these challenges, N. Behboudi et al. [7] conducted a comprehensive review of 191 studies published between 2019 and 2024. The authors classified the analysed papers into five categories: accident risk prediction, accident frequency prediction, accident severity, and duration prediction, along with statistical modeling. This study highlights advances in data integration and ML techniques but identifies key gaps, including limited standardized datasets, insufficient spatio-temporal modeling, challenges in generalizability across regions, and a lack of explainability to enhance trust in predictions.

In one notable effort to address these gaps, M. Wu et al. [9] proposed a hybrid Bayesian Network–Random Forest model for real-time crash prediction. They leveraged high-resolution traffic data from a 13.8-mile section of the I-5 in Los Angeles. First, Random Forest ranked features by Gini index, capturing spatial gradients in flow, speed, and occupancy. Next, the Bayesian Network used these ranked features to forecast crashes. Evaluated via ROC curves, the model reached 70.46 % sensitivity and a 16.07 % false-alarm rate—surpassing previous approaches. This work underscores the importance of spatio-temporal variations and delivers improved accuracy for real-time traffic management.

Extending the focus on dynamics to include preventive measures, Z. Chen et al. [10] introduced a real-time crash prediction and prevention method that integrates crash risk estimation with traffic control strategy evaluation. They used a Cell Transmission Model (CTM) for traffic simulation and binary logistic regression for crash probability estimation. Their method not only identifies high-risk scenarios in real time but also evaluates control strategies—such as Variable Speed Limits (VSL)—demonstrating through freeway corridor case studies a clear reduction in crash risk without compromising traffic flow.

To further explore algorithmic performance, A. Venkat et al. [11] compared multiple machine learning classifiers—Support Vector Machines, Artificial Neural Networks, Random Forests, and Decision Trees—within a comprehensive end-to-end pipeline covering data acquisition, pre-processing, feature selection, and model validation. Their findings illustrate how careful algorithm choice and feature engineering can markedly boost predictive accuracy.

Shifting attention to pre-crash behaviour, Z. Zhang et al. [12] analyzed high-resolution Alabama traffic data, examining speed profiles and their fluctuations to predict single-vehicle, rear-end, and sideswipe collisions. Among Random Forest, SVM, and Extreme Gradient Boosting, Random Forest proved superior for rear-end crashes. The use of permutation feature importance and partial dependence plots shed light on speed variance and deceleration as primary risk factors, thereby enhancing model interpretability.

Finally, focusing on localized high-risk areas, M. Mouaici et al. [6] created a real-time risk-prediction model for critical zones in France. Using a dataset of 210,007 accidents over four years, the authors identified 22 critical zones and generated 770,880 observations by simulating non-accident scenarios. Incorporating 35 features from traffic, weather, infrastructure, and accident data, they developed an enhanced Weighted Classification Model with Exponential Ponderation, outperforming traditional models like Random Forests in precision, recall, and F1-score.

Together, these contributions chart a clear path forward: developing hybrid, end-to-end frameworks that rigorously incorporate spatio-temporal nuances and prioritize model explainability, with the ultimate goal of enabling truly proactive traffic-safety management. Building on these insights, this paper aims to develop a traffic-accident prediction system that combines accuracy, adaptability and transparency to support proactive road-safety interventions:

1. **Real-Time Accident Prediction**: We propose a solution that analyzes real-time traffic and environmental data to assess accident risk in identified accident-prone zones,
2. **Improved Generalizability with Clustering**: Our approach divides accident-prone zones into homogeneous clusters, enhancing model generalizability to new zones by capturing localized patterns.
3. **Enhanced Interpretability through Explainable AI**: To foster user trust and facilitate operational decision-making, we integrate an Explainable AI module based on LIME. For each alarm, the model generates a concise, human-readable explanation that highlights the key factors driving the predicted risk.

## II. Proposed Approach

The proposed approach aims at predicting real-time accidents occurrence while ensuring generalizability and providing textual explanations. It identifies accident-prone zones using accident historical data and groups them into clusters based on geographic location, traffic, weather conditions, and infrastructure data. Specialized models are trained for each cluster, and a similarity-based technique is used to assign new zones to the most relevant cluster for accurate predictions. LIME (Local Interpretable Model-Agnostic Explanations) is used to provide textual explanations for predictions [13]. Figure 1 illustrates our methodology, outlining the steps from historical data collection and zone identification to clustering, predictive modeling, generalization to new zones, and explanation of predictions.

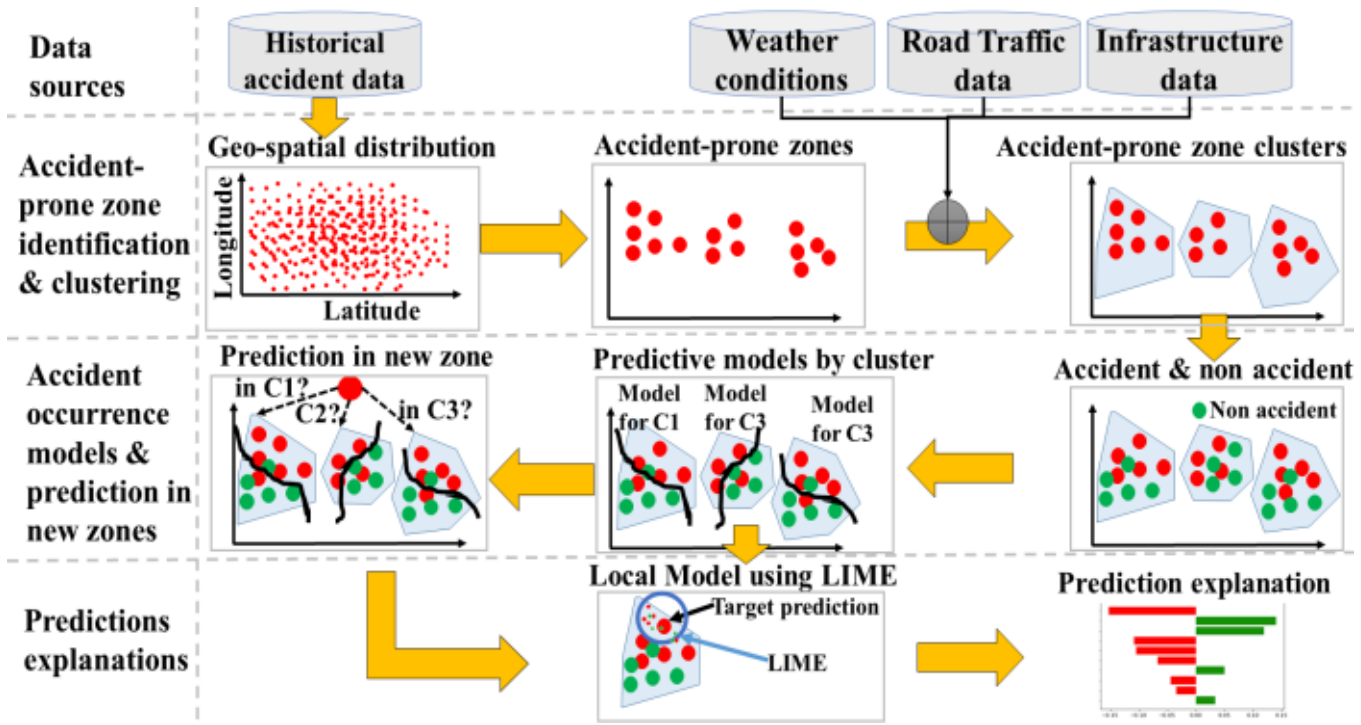

Figure 1: Cluster-Based Accident Prediction and Explanation Framework

### *A. Data Sources, Data Collection and Pre-Processing*

Our study uses accident data from ONISR (Observatoire national interministériel de la sécurité routière) over the past three years, comprising 157,561 accidents. These accidents resulted in 9,378 fatalities and 197,161 injuries, including 53,927 hospitalizations and 143,234 minor injuries. Each record contains the date, casualty count, and geographic coordinates (latitude and longitude). This dataset forms the basis for identifying accident-prone zones and extracting features for clustering and predictive modelling in this study.

To enrich the dataset, Weatherstack services (WS) are used to extract 42 weather-related features for each accident, based on its latitude, longitude, and date. These features provide insights into weather conditions at the time of the accident, including humidity, precipitation, temperature, wind speed, visibility, snowfall, rainfall, fog, and ice, among others.

Traffic data from the HERE API are integrated into the dataset, providing key metrics such as average speed, traffic density, speed limits, vehicle count, occupancy, congestion index, traffic volume, and speed variations: 80th percentile speed, speed standard deviation, and coefficient of variation.

We also use OpenStreetMap (OSM) data to analyze road network infrastructure at accident sites. This includes attributes like intersection type, lane count at intersections and on roads, traffic direction, and speed limits. OSM data helps us better understand how road design affects accident risk.

After data collection, several pre-processing steps are applied to structure the data. Categorical features are converted to numerical values for model compatibility, and datasets are merged using GPS coordinates and full date (of each accident) to ensure consistency. Feature selection is applied to remove highly correlated features and reduces redundancy, while numerical values are normalized for comparability across different scales. These steps enhance the dataset’s coherence, making it suitable for clustering and predictive modeling. Following pre-processing, 48 predictive features are selected to describe each accident observation. The data sources and the main features of this study are summarized in TABLE 1:

TABLE 1: Data Sources And Mains Features

| Data(Sources) | #var. | Main Features |
| --- | --- | --- |
| Accident data (ONISR) | 4 | GPS coordinates, full date, gravity, description. |
| Weather data (WS) | 28 | Temperature, wind speed, visibility, precipitation, snowfall, rainfall, etc. |
| Traffic data (HERE API) | 12 | Flow, occupancy, congestion index, traffic volume, speed metrics, etc. |
| Infrastructure data (OSM) | 4 | Intersection type, lanes on road and direction, speed limits. |

These 48 features will serve as input for the predictive models trained to assess accident risk, forming the basis for our clustering and forecasting approach.

### *B. Accident-Prone Zones Identification*

As shown in Figure 1, we first use historical accident data (ONISR) to analyze accident locations based on latitude and longitude. This helps identify accident hotspots and assess areas with high accident frequency. By evaluating accident density, we group them into accident-prone zones with a **1 km radius** based on empirical data [6]. This radius strikes a balance between local precision and coverage, capturing nearby hotspots while remaining specific to high-risk zones.

The **Haversine** distance is used to measure proximity, calculating the distance between accident locations based on their coordinates. This method ensures spatially cohesive accident zones with a common context. With our dataset of 157,561 accidents over three years, we identified **88 accident-prone zones** across France. Descriptive statistical analysis reveals significant variations in accident frequency among these zones. The most hazardous zone recorded 2,935 accidents, averaging 2.68 per day, while the least affected zone had only 42 accidents. Each zone includes all accidents within its area over the past three years. The large disparity in accident frequency emphasizes the need to group zones into clusters based on multi-criteria similarities, ensuring effective training of predictive models for each cluster.

### *C. Accident-Prone Zones Clustering*

To enhance predictive model effectiveness and generalize accident risk predictions to new zones, we group accident-prone zones into clusters based on multi-criteria similarities (Figure 1). This clustering identifies zones with shared characteristics, such as accident patterns, weather conditions, traffic flow, and road infrastructure, enabling more targeted and accurate predictions.

We use the **DBSCAN (Density-Based Spatial Clustering of Applications with Noise)** algorithm to cluster accident-prone zones. DBSCAN is well-suited for this task as it does not require a predefined number of clusters, can identify clusters of arbitrary shapes, and is robust to noise, which is essential given the variability in accident distribution To perform the clustering, we match accident data from each identified accident-prone zone with meteorological data, road traffic data, and infrastructure information. Using these combined features, we calculate similarities between zones using DBSCAN to group those with high similarity into the same cluster. This approach ensures that accident-prone zones sharing similar environmental and structural characteristics are clustered together, enabling the development of more specialized and context-aware predictive models.

We apply DBSCAN to the identified 88 accident-prone zones, using features from weather, traffic, and infrastructure data. After tuning the parameters for optimal group consistency, we identified **6 main clusters**, with some zones classified as noise. These clusters are presented in TABLE 2.

TABLE 2: Accident-Prone Zones Clusters

| Cluster | Nb. Zones | Total Accidents | Average /zone |
| --- | --- | --- | --- |
| C1 | 18 | 42,735 | 2,374 |
| C2 | 15 | 33,542 | 2,236 |
| C3 | 14 | 27,892 | 1,992 |
| C4 | 12 | 19,834 | 1,653 |
| C5 | 16 | 17,212 | 1,076 |
| C6 | 9 | 9,085 | 1,009 |
| Noise | 4 | 2,950 | 738 |

With these clusters, we aim to create tailored predictive models by analyzing accident risks within contextually similar environments, rather than using a general model across all zones. Each cluster groups accident-prone zones with common characteristics, allowing models to specialize for each environment. Training models on these defined clusters may improve prediction accuracy by capturing specific risk factors. Furthermore, the idea behind this clustering approach is to enhance the generalization of predictions to new zones. When a previously unstudied zone is introduced, its similarity to existing clusters can be assessed, and it can be assigned to the most relevant group using similarity-based techniques. This enables the use of pre-trained models from the closest cluster to predict accident risks, even in zones with limited historical data. Zones classified as noise are removed from the dataset (TABLE **2**).

### *D. Non-Accident and Data Labelling for Predictions*

To ensure effective real-time accident occurrence prediction, the dataset must include both accident and non-accident instances. This allows the model to learn the conditions that differentiate an imminent accident scenario from a normal traffic situation. The modelling data were prepared by collecting weather, traffic, and infrastructure data for each hour leading up to an accident. Specifically, for every recorded accident, **we retrieve data for the six hours preceding** the crash to capture the evolving conditions. This historical window helps the model understand how different factors change before an accident occurs. Each time instance within this six-hour window is labelled to train the model for predicting accidents up to one hour in advance:

- If an accident occurred **at hour t, then observations at t and t-1 are labelled as 1 (Accident)**, indicating that an accident is imminent within the next hour.
- Observations **t-2 to t-6 are labelled as 0 (Non-Accident)**

By structuring the labels this way, the models are trained to identify risk patterns and predict whether an accident will occur in the next hour based on the most recent data.

This non-accident instances generation significantly expands the dataset, as each accident generates six additional observations. TABLE 3 summarizes the final dataset per cluster, including both accident and non-accident instances.

TABLE 3: Accident and Non Accident Data For Each Cluster

| Cluster | Accident Observations | Non-Accident Observations | Total Observations |
| --- | --- | --- | --- |
| C1 | 42,735 | 256,410 | 299,145 |
| C2 | 33,542 | 201,252 | 234,794 |
| C3 | 27,892 | 167,352 | 195,244 |
| C4 | 19,834 | 119,004 | 138,838 |
| C5 | 17,212 | 103,272 | 120,484 |
| C6 | 9,085 | 54,510 | 63,595 |

This structured dataset enables the models to differentiate between accident-prone and non-accident situations. By training on this six-hour predictive window, the models learn to anticipate accidents occurrence in real-time, supporting proactive accident prevention strategies.

### *E. Train Predictive Models for Each Cluster*

The goal is to develop a binary classification model for real-time accident occurrence prediction. Given a set observations describing traffic, weather, and infrastructure conditions, the models determine whether an accident is likely to occur within the next hour. Mathematically, this is defined as:

$$P(Y = 1 \mid X) = f(X), \textit{ where}$$

- $Y \epsilon \{0, 1\}$: accident occurrence status, where **1 indicates an accident and 0 indicates no accident.**
- $X$: set of features (traffic, weather, infrastructure).
- $f(X)$ is the predictive function learned by the model.

Since each cluster groups accident-prone zones with similar meteorological, traffic, and infrastructure data, we train separate predictive models for each of the six identified clusters. This clustering-based approach allows each model to specialize in accident risk factors specific to its cluster.

We train five commonly used machine learning models for accident prediction, along with a meta-model proposed in [6]. These models include Decision Trees (**DT**); Random Forests (**RF**); eXtreme Gradient Boosting (**XGB**); Artificial Neural Networks (**ANN**); and Support Vector Machines (**SVM**). Additionally, we employ a Weighted Classification Model (**WCM**), a meta-model that utilizes weighted learning techniques to further improve predictive performance [6].

Training each model independently on the six clusters aims to adapt predictions to the shared characteristics of accident-prone zones within each group. This approach seeks to improve model generalization, potentially leading to more accurate and context-aware accident predictions in real-time.

## *F. Prediction in New Zones*

To extend accident occurrence prediction to new zones with little or no historical accident data, we leverage the cluster-based approach developed in the previous steps. Instead of applying a single global model, we assign the new zone to one of the six pre-identified clusters based on its localisation, weather conditions, traffic data, and infrastructure characteristics. This ensures that predictions are made using a model trained on zones with similar conditions, leading to more context-aware forecasts. When a new zone $Z_{new}$ is introduced, it will be assigned to the most similar cluster. This requires computing the distance between the new zone and each cluster, ensuring that the selected model aligns with the zone’s characteristics. The key challenge is to define a distance metric that evaluates the similarity between $Z_{new}$ and an entire cluster, rather than just a single accident. This assignment process follows three steps, as outlined below.

### Step 1: Define the representation of a cluster

Each cluster $C_i$ is made up of multiple accident-prone zones $\{Z_{i1}, Z_{i2} \ldots Z_{im}\}$. To compute the similarity between $Z_{new}$ and a cluster $C_i$, we first summarize the cluster by computing its centroid representation as:

$$X_{Ci} = \frac{1}{m} \sum_{j=1}^{m} X_{Zij} \quad \textit{Where:}$$

- $X_{Ci}$: features vector representation of cluster $C_i$.
- $m$: number of zones in the cluster.
- $X_{Zij}$: features vector of an individual zone $Z_{ij}$ within the cluster. It includes aggregated values for localisation, weather conditions, traffic and infrastructure data.

This means that each cluster is represented by the average feature vector of all zones in that cluster.

### Step 2: Similarity between new zone and each cluster

Once we have a single representation $X_{Ci}$ for each cluster, we calculate the similarity between $Z_{new}$ and each cluster $C_i$ using the Euclidean distance:

$$d(Z_{new}, C_i) = \sqrt{{d_{geo}}^2 + {d_{weather}}^2 + {d_{traffic}}^2 + {d_{infra}}^2}$$

- $d_{geo}$: Haversine distance between $Z_{new}$ and the cluster centroid $C_i$.
- $d_{traffic}$: Difference in traffic conditions between $Z_{new}$ and $C_i$
- $d_{weather}$: Difference in weather conditions between $Z_{new}$ and $C_i$
- $d_{infra}$: Difference in infrastructure features.

### Step 3: Assign the New Zone to the Closest Cluster

The new zone $Z_{new}$ is assigned to the cluster $C_{Best}$ with the smallest distance $d(Z_{new}, C_i)$:

$$C_{Best} = \arg\min d(Z_{new}, C_i)$$

Then, the most relevant predictive model trained on the best cluster $C_{Best}$ is used to predict the accident occurrence for $Z_{new}$. This method aims to enhance the generalizability of accident occurrence predictions to new zones by using models trained on zones with similar characteristics. By classifying new zones into the most suitable cluster, the system adapts easily without requiring extensive retraining. Its scalability ensures dynamic application as traffic and weather conditions change, enabling real-time predictions across varying contexts.

## *G. Predictions Explanation Using LIME*

Understanding why a model predicts a high accident risk in a specific zone at a given time is crucial for both interpretability and decision-making. To achieve this, we use Local Interpretable Model-Agnostic Explanations(LIME)[13] to provide textual explanation for each prediction. LIME works by perturbing the input data and observing how small changes affect the model’s predictions. It creates a set of synthetic instances around the original input and assigns them new predictions using the trained model. A simplified interpretable model, such as a linear regression, is then fitted to approximate how each feature influences the prediction. This method helps identify which features—weather conditions, traffic patterns, or infrastructure characteristics—contributed the most to an accident prediction.

LIME is applied separately to each of the six cluster-specific models, ensuring that explanations remain contextually relevant to the specific characteristics of each cluster. To enhance interpretability and usability, we generate natural language explanations text for each prediction based on LIME's feature importance analysis. This text-based explanation provides road safety authorities and traffic managers with insights into accident risk factors, enabling proactive interventions such as adjusting traffic signals, deploying warning systems, or implementing speed reductions. By integrating LIME and generating natural language explanations, we aim to make accident predictions more transparent and understandable ensuring that predictive insights can contribute to improved road safety strategies.

## III. EXPERIMENTS AND RESULTS ANALYSIS

To evaluate our accident occurrence prediction models, we split the dataset into 80% for training and 20% for testing across the six identified clusters. As mentioned above, we trained six separate models—**SVM**, **DT**, **RF**, **XGB**, **ANN**, and **WCM**—one for each cluster.

### *A. Handling Class Imbalance with SMOTE*

Since accident occurrence is rare compared to non-accident instances, we applied Synthetic Minority Over-sampling Technique (SMOTE) to balance the training data. SMOTE generates synthetic accident cases to ensure an equal number of accident and non-accident observations. For example, in **cluster C1**, the original training dataset contained 34,188 accident cases (42,735 * 0.80 after splitting data) and 205,128 non-accident cases. After applying SMOTE, we generated an additional 170,940 synthetic accidents to balance the dataset at 205,128 accidents and 205,128 non-accidents. We applied the same process to all other clusters to balance the number of accident and non-accident observations within each cluster.

### *B. Evaluation Results and Comparison*

Our models were trained on the balanced datasets in each cluster but evaluated on the original 20% test data, which was not oversampled, ensuring a realistic assessment of performance. The results obtained by each model trained separately for each cluster are averaged across all clusters and then compared with those of a single global model trained on all zones collectively. For the single global model, training was performed using 80% of the entire dataset (all zones), with SMOTE applied to balance accident and non-accident cases. The remaining 20% of the entire dataset, which preserved the natural class distribution, was used to evaluate the global model. This allows us to assess how well the global model generalizes across different zones and compare its performances against the cluster-based models. TABLE 4 presents the predictive performance of the models using three key evaluation metrics: **Precision, Recall, and F1-score**. The first set of columns shows the results of a global model trained on all zones without clustering, while the second set presents the average performance (from the six clusters) of models trained separately for each cluster.

TABLE 4: EVALUATION RESULTS - GLOBAL MODEL VS MODEL BY CLUSTER

| **Model** | **Model for all zones** | | | **One model by cluster** | | |
|---|---|---|---|---|---|---|
| | Pre. | Rec. | F1-score | Mean Pre. | Mean Rec. | Mean F1-score |
| SVM | .52 | .511 | .515 | .508 | .479 | .493 |
| DT | .534 | .534 | .534 | .528 | .625 | .572 |
| RF | .565 | .623 | .593 | .637 | .602 | .619 |
| XGB | .559 | .642 | .598 | **.675** | .625 | **.649** |
| ANN | .566 | .578 | .572 | .60 | **.65** | .624 |
| WCM | .605 | .601 | .603 | .64 | .63 | .635 |

The results demonstrate the advantages of the cluster-based approach in improving predictive performance compared to a single global model. Models trained per cluster consistently achieve higher recall, particularly for DT (0.534 → 0.625), WCM (0.601 → 0.63), and ANN (0.578 → 0.650), indicating better accident occurrence detection. The F1-score, which balances precision and recall, also improves significantly, with XGB increasing from 0.598 to 0.649 and WCM from 0.603 to 0.635, confirming that specialized models better capture accident risks. Training models within clusters allows them to learn patterns specific to meteorological, traffic, and infrastructure conditions, leading to more tailored predictions, whereas the global model struggles with the heterogeneity of all zones combined. By grouping accident-prone zones with similar characteristics, the models learn from more homogeneous data, reducing noise and improving predictions of accidents occurrence. While the global model captures overarching trends, the cluster-based method provides more context-aware and precise predictions, making it a more effective solution for real-time accident risk.

### *C. Predictions Generalisation to New Zones*

To evaluate the generalization capability of our predictions to new zones, we randomly removed one accident-prone zone from each cluster, resulting in six excluded zones. The predictive models were retrained on the remaining data within each cluster, while the global models were also retrained on all available data except these six zones. Using our similarity approach, we assess the similarity between the removed zones and the six clusters identified, which allows us to reinsert them into their original groups. The cluster-specific models were subsequently used to predict accident occurrences in the reintroduced zones, while the global model, trained without these zones, provided predictions for the same zones.

Comparing the results, we observed that the cluster-based models consistently outperformed the global models in predicting accidents occurrence within the six zones. For instance, on Zone 1, the best-performing model was WCM, achieving an F1-score of 0.605, compared to 0.574 obtained by ANN as the best global model. On average, across the six zones, the F1-score improved by 3.2% using cluster-based models over the global models. Figure 2 illustrates the F1-scores obtained by the best-performing cluster-based models compared to the best global model for each of the six zones.

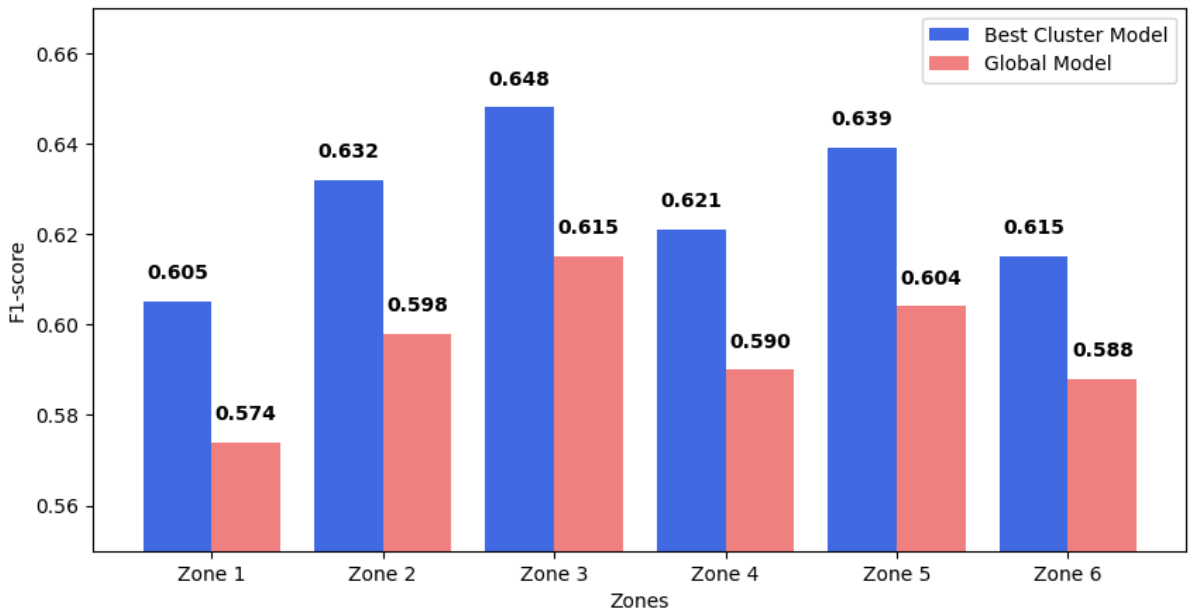

Figure 2: Comparison of F1-score Between Cluster-Based and Global models

### *D. Predictions Explanation*

To ensure interpretability, our approach generates textual explanations alongside accident occurrence predictions. By using LIME, we identify the most influential factors contributing to a high accident probability in each case. For example, if the model predicts a high accident risk for a specific zone within Cluster 3, LIME is used to highlight the dominant factors as indicated by the Figure 3.

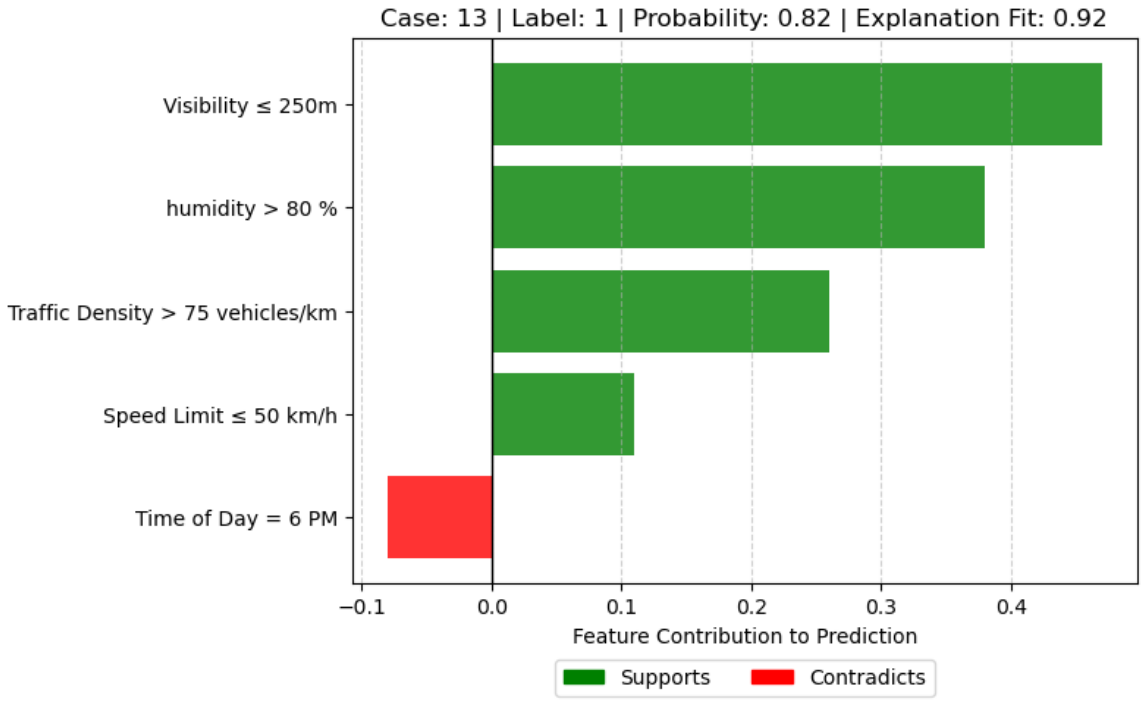

Figure 3: Features Contributions by LIME

For the example presented in Figure 3 (case N° 13 predicted as an accident in C3), our system generates a textual explanation based on the values of the key features identified by LIME. The explanation is produced in natural language:

*"The model predicts a high risk of accident in this zone due to poor weather conditions (250m visibility and 80% humidity), combined with severe traffic congestion (75 vehicles/km and speed limit of 50 km/h)".*

By providing such explanations, our system seeks to enhance trust and usability, allowing traffic authorities to take proactive measures based on the identified risk factors.

## IV. Conclusion

This paper presents a clustering-based framework for real-time traffic accident prediction that explicitly captures localized risk patterns and adapts dynamically to heterogeneous road environments. We first identify accident-prone zones by analyzing the geospatial concentration of historical crashes, then group these zones into homogeneous clusters using a density-based algorithm. For each cluster, we train a specialized predictive model on integrated traffic, weather, and infrastructure data—enabling the system to learn context-specific relationships that a single global model cannot discern. When a new zone emerges, it is automatically assigned to the nearest cluster via a similarity metric, allowing the corresponding pre-trained model to deliver accurate predictions without retraining. Finally, we generate natural-language explanations via LIME to ensure interpretability, highlighting the dominant factors that drive each accident prediction. This end-to-end methodology not only enhances detection of high-risk situations but also provides transparent insights for proactive road-safety interventions.

Experimental results demonstrate that cluster-tailored models consistently outperform a global baseline—achieving on average a 3.5 % increase in F1-score and substantially higher recall, thereby reducing the likelihood of missed accident warnings. When we apply the framework to six entirely new zones, the cluster-based models maintain superior predictive performance, confirming the robustness and scalability of our assignment strategy. By integrating explainable AI, our system delivers on-the-fly textual justifications for each alert, empowering traffic authorities with actionable understanding of underlying causes.

However, this work has some limitations. First, our clustering relies on static historical data and may not fully capture evolving traffic dynamics or sudden changes in road use. Second, model performance depends on the completeness and accuracy of input data; areas with sparse sensors or reporting may still suffer from prediction bias. Third, while LIME offers valuable local explanations, its sensitivity to parameter settings can sometimes yield inconsistent interpretations of complex feature interactions.

Future work will explore dynamic, real-time clustering to adapt to shifting traffic patterns and will integrate live data streams for on-the-fly model updates. We will also investigate hybrid explainability methods to strengthen interpretability in more complex scenarios and assess scalability across larger, more heterogeneous networks.

## V. Acknowledgement

This work was financed by the company Logipro (Le Puy-en-Velay, France). We gratefully thank them for their support.